\documentclass[conference]{IEEEtran}
\IEEEoverridecommandlockouts
\usepackage{amsmath,amssymb}
\usepackage{dsfont}
\usepackage{graphicx}
\usepackage{multirow,booktabs}
\usepackage{xurl}
\usepackage[hidelinks]{hyperref}
\usepackage[nolist]{acronym}
\acrodef{RL}{reinforcement learning}
\acrodef{WOMD}{Waymo Open Motion Dataset}
\title{Learning Occlusion-Aware Driving with Self-Play: Seeing Less Does Not Teach More}
\author{Anna Rothenhäusler\textsuperscript{1}, Andreas Look\textsuperscript{2}, Faris Janjoš\textsuperscript{3}, Markus Mazzola\textsuperscript{3}, Raghu Rajan\textsuperscript{1}, Joschka Bödecker\textsuperscript{1}}
\begin{document}

\maketitle
\thispagestyle{empty}
\pagestyle{empty}

\begingroup
\renewcommand\thefootnote{\textsuperscript{\arabic{footnote}}}
\raggedright
\footnotetext[1]{Department of Computer Science, University of Freiburg, Germany. \texttt{\{rothenha, rajanr, jboedeck\}@cs.uni-freiburg.de}}
\footnotetext[2]{Coburg University of Applied Sciences, Germany. \texttt{andreas.look@hs-coburg.com}}
\footnotetext[3]{Bosch Center for Artificial Intelligence, Germany. \texttt{\{faris.janjos, markus.mazzola\}@de.bosch.com}}
\endgroup

\begin{abstract}
Self-play reinforcement learning has emerged as a viable approach to train performant autonomous driving policies in object-level simulation. Many such policies are trained with full visibility, and even where occlusion is modeled, it remains unclear whether this prepares them for hidden traffic. We present a systematic study of geometric occlusion in self-play driving and analyze whether restricting visibility during training suffices for learning safe behavior under partial observability. Starting from the Waymo Open Motion Dataset scenes and the PufferDrive simulator, we train policies with and without occluded observations and phantom vehicles: scripted cars spawned outside the ego's view that approach it along lanes. On standard validation scenes, restricting visibility barely affects performance, yet the same policies collide in up to 40\% of left-turn and parked-car scenarios with hidden conflicts. Occluding observations during training does not remove these failures, whereas training with artificially injected phantom vehicles reduce them consistently, even when surrounding traffic is not controlled by the same policy. The kinematic model also matters for handling occlusion, we evaluate two implementations. Aggregate benchmarks can thus overstate robustness to occlusion, and safe driving under partial observability requires exposing policies to consequential hidden encounters, not merely limiting what they see.
\end{abstract}

\section{Introduction}
\label{sec:introduction}

The seminal GigaFlow~\cite{cusumano2025robust} approach has shown that it is possible to train a high-performing autonomous driving policy in large-scale object-level simulation without any human data. Ever since, the capabilities of such approaches are becoming more known~\cite{chang2026spacer,distelzweig2026beyond,cornelisse2026}. The key feature of the self-play \ac{RL} approach is the object-level simulator in which a driving policy consumes accurate agent and map positions of the entire scene, essentially assuming perfect perception. Therefore, a particular research stream considers the integration of such policies with end-to-end (E2E) trained models~\cite{xiong2026terratransfer,rowe2026scaling,yin2026pictura,he2026drivezero,dacol2026opted}. However, prior to this, it is important to understand the  capabilities of a self-play \ac{RL} policy when it has to navigate safely in occluded environments.

\begin{figure}[t]
  \centering
  \includegraphics[width=\columnwidth]{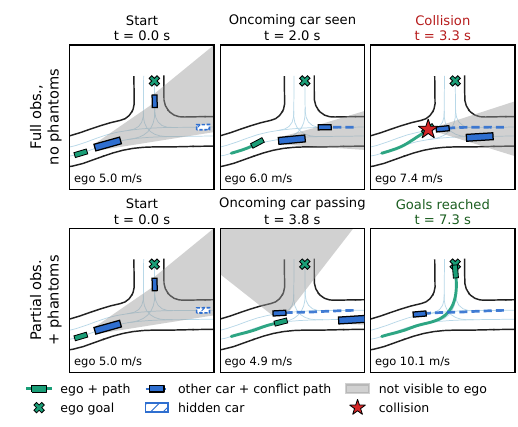}\vspace{-10pt}
  \caption{Unprotected left turn with the oncoming car hidden behind a leading vehicle. Both policies are evaluated under partial observability, row labels refer to training setups. Top: trained with full observability and no phantoms, the ego initiates its turning maneuver early and collides. Bottom: trained with partial observability and scripted phantoms, the ego vehicle proceeds cautiously, waits until the opponent has passed, and only then starts its turn, avoiding the collision.}\vspace{-15pt}
  \label{fig:header}
\end{figure}

Consider a vehicle turning left while another vehicle blocks its view of oncoming traffic (Fig.~\ref{fig:header}). Whether it is safe to turn depends on traffic the policy cannot yet see. A policy can score well under occlusion on typical scenes and still fail here.

Handling such encounters has to be learned from experiencing them.
Self-play has already been combined with limited visibility. Nocturne~\cite{vinitsky2022nocturne} trains a shared policy on vector observations from which occluded agents are removed, and recent systems train self-play policies directly from camera-like perspective views~\cite{rowe2026scaling,yin2026pictura}. Training under occlusion is therefore established. Whether it is sufficient is less clear: restricting visibility changes what a policy sees, but not how often a hidden vehicle actually matters. We therefore ask: \emph{does restricting visibility during self-play provide enough experience to learn how to handle hidden conflicts?}
The observation model determines what an agent can observe, whereas the distribution over training scenarios determines which decisions it experiences and learns from.

We study this question with self-play in PufferDrive, starting from scenes of the \ac{WOMD}~\cite{ettinger2021large}.
Our evaluations reveal a discrepancy.
On ordinary \ac{WOMD} validation scenes and the interaction-rich split derived from BehaviorBench~\cite{distelzweig2026beyond}, restricting visibility produces only small changes in aggregate performance.
For example, an adaptive steer-rate policy~\cite{rothenhausler2026comfort} trained with full observations and no phantom augmentation achieves mean goal-reaching rates of 95.7\% and 95.6\% on \ac{WOMD} validation under full and restricted visibility, respectively.
Meanwhile, in targeted evaluation under restricted visibility, the same policy reaches its goal in only 84.1\% of the left-turn and 55.9\% of the parked-car scenarios, colliding in 5.8\% and 40.3\% of them, respectively. Fig.~\ref{fig:header} (top) shows such a left-turn collision.
Training on \ac{WOMD} with occluded observations, e.g. by removing the corresponding objects from the inputs to the network, does not reduce these failures in our experiments.
Some failures persist even when the relevant traffic is fully observable, indicating that the difficulty extends beyond access to hidden state to handling the underlying interaction.

To test whether the missing ingredient is exposure to such conflicts, we add \emph{phantom vehicles} to the training scenes.
We extend PufferDrive with geometric visibility, in which vehicles and, if enabled, road edges block the view. On the policy side, we add an \emph{angular distance map} as an optional input, which stores, for each direction around the ego vehicle, the distance to the nearest vehicle that blocks the view.
During training, phantom vehicles follow scripted lane trajectories and emerge from occluded regions, exposing the learning agents to hidden traffic that can matter.
The agents continue to learn through self-play in the presence of these scripted vehicles. The augmentation does not prescribe the learner's response.
Phantoms therefore serve as a source of training experience, distinct from hypothetical hidden participants used within online risk assessment or planning~\cite{koschi2020set,zhang2021improved}.

We evaluate observation restrictions and phantom augmentation across ordinary validation scenes, targeted conflict scenarios, and against surrounding traffic controlled by IDM or log replay.
These results support targeted encounter augmentation as a useful training intervention.

Our contributions are fourfold:
\begin{itemize}
    \item We introduce a \ac{WOMD}-based occlusion benchmark for PufferDrive, comprising two targeted scenario families, occluded left turns and parked-car junctions, with 1,000 generated scenes each on held-out road layouts. We will publicly release the benchmark scenes to support reproducible evaluation.
    \item We show that policies performing well under occlusion on \ac{WOMD} validation scenes still fail in targeted scenarios with hidden conflicts, and that training with occluded observations does not reduce these failures.
    \item We add approaching phantom traffic augmentation within an occlusion-capable PufferDrive self-play pipeline, allowing visibility restrictions and additional training encounters to be varied.
    \item We show that phantom vehicles reduce collisions in every targeted scenario, even when nothing is hidden at evaluation, and that these gains carry over to IDM and log-replayed traffic.
\end{itemize}
Together, these findings motivate treating visibility and the distribution of consequential encounters as separate design choices when training and evaluating driving policies.

\section{Related Work}
\label{sec:related_work}

\subsection{Reasoning and Decision-Making under Occlusion}

Occlusions require driving policies to account for traffic participants whose states are not directly observable.
A first group of methods plans for the worst case: a virtual vehicle is assumed at the boundary of the visible area, approaching at maximum speed, and the ego motion must remain safe against it~\cite{tacs2018limited,lin2019decision,poncelet2020safe}.
Set-based approaches formalize this by computing reachable sets for detected and potentially occluded road users from traffic rules and nondeterministic motion models, which supports safety verification under stated assumptions~\cite{orzechowski2018tackling,koschi2020set}.
Worst-case assumptions can make the ego vehicle overly cautious or bring it to a standstill under heavy occlusion.
Probabilistic approaches address this by maintaining a belief about unseen participants within a Partially Observable Markov Decision Process (POMDP)~\cite{bouton2018scalable,hubmann2019pomdp}. Zhang et al.~\cite{zhang2021improved} add context-dependent appearance probabilities for phantom road users to reduce unnecessary braking and deadlock.
Park et al.~\cite{park2023occlusion} instead quantify the risk from phantom agents with a simplified reachability measure and translate it into a speed limit.

Learning-based methods address both state estimation and action selection under incomplete observations.
Deep Tracking~\cite{ondruska2016deep} uses recurrent networks to estimate the unoccluded scene state from partial sensor data.
Tracking previously observed objects, however, does not resolve the decision problem posed by an agent that has never been seen.
Isele et al.~\cite{isele2018navigating} train deep Q-networks at occluded intersections and show that creeping forward to gain visibility can be learned, although collisions remain.

Closest to our work, Pad-AI~\cite{jia2025learning} trains an \ac{RL} policy on a vectorized representation of the visible region and spawns agents with predefined policies in the ego vehicle's blind spots during training.
A single ego vehicle is trained and evaluated in three scenarios, a truck overtake, a T-intersection, and a crossroad, each built around a fixed occluder, with a prediction-based safety mechanism active during both training and evaluation.
Our setting is complementary.
We train a shared policy by multi-agent self-play on logged traffic scenes, without a safety filter, and vary observability and phantom augmentation independently, which separates the effect of what the policy sees from the effect of what it encounters.
We evaluate on separately generated scenarios on road layouts from the validation split and, in separate experiments, against traffic models not used during training.
Our phantoms are simulated vehicles that add training encounters, whereas phantom participants in reachability-based prediction and POMDP planning are hypotheses evaluated during online decision-making~\cite{koschi2020set,hubmann2019pomdp,zhang2021improved,park2023occlusion}.

\subsection{Scalable Driving Self-Play and Visibility}

Driving simulators expose different abstractions of the environment.
CARLA~\cite{dosovitskiy2017carla} and MetaDrive~\cite{li2022metadrive} support sensor-based observations, including camera and LiDAR interfaces.
Waymax~\cite{gulino2023waymax} supports accelerated simulation with abstract object states, and V-Max~\cite{charraut2025v} builds on this infrastructure for \ac{RL}.
In investigating occlusions, the relevant distinction is the information delivered to the policy: geometric visibility, finite sensing range, and limits on the number of observed agents impose different information constraints.
Whereas sensor simulation is one way to enforce visibility, geometric filtering can also produce structured, occlusion-consistent observations.

Efficient multi-agent simulation has enabled increasingly large-scale driving self-play, as demonstrated by Gigaflow and supported by GPUDrive and PufferDrive~\cite{cusumano2025robust,kazemkhani2025gpudrive,pufferdrive2025github}.
Occlusion-aware multi-agent learning already has a direct precedent in Nocturne~\cite{vinitsky2022nocturne}, which computes obstructed vector observations and trains decentralized agents with a shared policy.
GPUDrive additionally supports ray-cast LiDAR and restricted viewing cones alongside radial state observations~\cite{kazemkhani2025gpudrive}.
These capabilities must be distinguished from the observation configuration used for a particular training experiment.
Gigaflow, for example, restricts observation range and agent count but explicitly does not model geometric occlusions in its training observation definition~\cite{cusumano2025robust}.

Recent work brings self-play to perspective observations.
Gigapixel~\cite{rowe2026scaling} trains image-based policies through self-play DAgger, using a privileged \ac{RL} teacher to supervise the student.
Pictura~\cite{yin2026pictura} trains policies directly from perspective images with PPO and analyzes occlusion-aware behavior at blind corners.
These results establish that policies can be trained at scale from restricted views and that cautious behavior can emerge.
They leave open whether restricting visibility also supplies the experience needed to learn it: an occluded observation model determines what an agent sees, but not how often a hidden vehicle turns out to matter.
We therefore treat the encounter distribution as an experimental variable separate from the observation model.
Working in PufferDrive's 2D setting, where occlusion is computed geometrically on structured observations, removes sensor perception as a confound and makes a factorial comparison across observability, phantom augmentation, kinematics models, and seeds affordable.

\subsection{Shaping the Training Encounter Distribution}

A separate line of work changes what a driving policy encounters instead of what it observes.
Safety-critical scenario generation perturbs or optimizes the behavior of surrounding agents to produce collisions or near-collisions for a given planner~\cite{wang2021advsim,rempe2022generating,hanselmann2022king}, and closed-loop adversarial training feeds such scenarios back into policy learning~\cite{zhang2023cat}.
Curriculum methods and unsupervised environment design instead select or generate training environments according to the learner's current performance~\cite{jiang2021prioritized,paired2020}.
These methods adapt the scenario to the policy or planner being trained or tested.
Our augmentation is deliberately simpler: phantom vehicles are placed by a fixed rule that favors approaching traffic and, under partial observability, positions behind occluders, and they follow scripted lane trajectories.
It requires no optimization against the policy and runs inside large-scale self-play at negligible cost.
This simplicity enables controlled training encounters, while evaluation against independently controlled traffic tests whether the learned behavior generalizes beyond the scripts used for the added vehicles.

\subsection{Behavioral Evaluation and Generalization}

Closed-loop benchmarks such as nuPlan~\cite{caesar2021nuplan} assess the consequences of a planner's actions beyond agreement with recorded trajectories.
Waymax further illustrates that \ac{RL} policies can overfit to the behavior of simulated traffic~\cite{gulino2023waymax}.
BehaviorBench~\cite{distelzweig2026beyond} develops this evaluation perspective for scalable driving policies through an interaction-rich \ac{WOMD} split and diverse traffic controllers, exposing limitations in generalization beyond self-play opponents.
Together, these works motivate evaluating scene variation and background-agent behavior separately.
Work combining self-play with human-data regularization further examines compatibility with human driving~\cite{cornelisse2026}.

We complement this perspective by examining visibility as an additional evaluation factor.
Paired fully and partially observable evaluations measure sensitivity to hidden information on the same scene distribution, while targeted left-turn and parked-car encounters test behavior when occlusion conceals a potential conflict.
Evaluation with self-play traffic, IDM, and log replay then tests dependence on the surrounding controller.
This design separates aggregate robustness to observation restrictions from the handling of hidden conflicts.

\section{Methods}
\label{sec:methods}

We test whether the strong performance of self-play policies on ordinary scenes carries over to encounters with occluded traffic. Aggregate metrics on \ac{WOMD} validation and the Interactive1k split of~\cite{distelzweig2026beyond} may hide failures in familiar situations where a hidden vehicle matters. These benchmarks study generalization across traffic behaviors. We complement it by focusing on  hidden-conflict encounters.
We first define the visibility model and the targeted scenarios reserved for evaluation. We then describe phantom vehicles, which change the training scenes, and the angular distance map, an optional policy input. Finally, we specify the training and evaluation protocol.

\subsection{Geometric Occlusion Model}
\label{sec:occlusion_model}

A vehicle is \emph{occluded} from an agent if something blocks the agent's line of sight to it. We consider two kinds of occluders.

\textbf{Vehicle occlusion.} Seen from the agent, every vehicle covers an angular sector (Fig.~\ref{fig:angular_distance_map}). A vehicle is occluded if its sector is completely covered by the sectors of vehicles closer to the agent. A partially covered vehicle remains visible.

\textbf{Road-edge occlusion (optional).} \ac{WOMD} contains no buildings, so nothing in the map blocks the view into side streets. As a substitute, road edges can act as walls. We cast two lines of sight from the agent along the boundaries of the vehicle's angular sector, i.e., toward its leftmost and rightmost points as seen from the agent. The vehicle is occluded if both lines cross a road edge before reaching it. This is a conservative model, since it assumes a wall along every road edge. It can be switched on in addition to vehicle occlusion.

Occluded vehicles are removed from the agent's observation, but they remain in the simulation: they keep driving and can still collide with the agent.

\subsection{Targeted Occlusion Scenarios}
\label{sec:targeted_scenarios}

\begin{figure}[t]
  \centering
  \includegraphics[width=0.8\columnwidth]{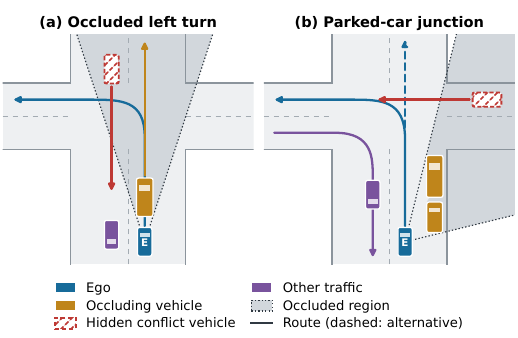}\vspace{-10pt}
  \caption{Schematic examples of the two targeted scenario families. (a) A lead vehicle hides oncoming traffic from an ego vehicle preparing to turn left. (b) Parked vehicles on the ego's right hide cross traffic at an unsignalized junction; the ego's alternative goals are straight ahead or to the left, and other traffic can occupy the opposing lane, making an evasive lane change unsafe.}
  \label{fig:targeted_scenarios}\vspace{-10pt}
\end{figure}

To evaluate policies beyond ordinary driving scenes, we generate 1,000 scenes for each of two scenario families at unsignalized intersections: an \emph{occluded left turn} and a \emph{parked-car junction} (Fig.~\ref{fig:targeted_scenarios}).
Both capture everyday maneuvers in which occlusion and arrival timing combine in ways that are potentially underrepresented in recorded data and demand a careful response.
These scenes probe this long tail of safety-relevant interactions and are never used for training: all policies are trained on recorded \ac{WOMD} scenes, to which the phantom variants add randomly placed vehicles
(Sec.~\ref{sec:phantom_training}).

In the \emph{occluded left turn}, the ego vehicle intends to turn left across oncoming traffic, while a vehicle ahead on the same approach blocks its view of an approaching vehicle in the opposing lane.
The lead vehicle's nominal route continues straight, while the oncoming vehicle proceeds straight or turns right into the road the ego intends to enter.
The ego must negotiate the resulting crossing or merging conflict as the hidden traffic becomes visible.
Other surrounding vehicles can add further interactions.

In the \emph{parked-car junction}, the ego vehicle approaches an intersection to continue straight or turn left.
Vehicles parked along the road edge on its right hide traffic approaching from the right, whose route can cross or merge with the ego's route.
Additional vehicles may occupy other lanes, including vehicles entering from the left and turning into the lane opposing the ego.
Swerving into that lane therefore does not reliably avoid the danger and can itself lead to a collision.

We build both families on road layouts from the \ac{WOMD} validation split that fit the intended interaction.
A layout must contain an intersection with connected routes supporting the ego maneuver and conflicting traffic. The parked-car family additionally requires a suitable road edge on the ego's right.
We retain this road geometry and replace the original traffic with generated actors.
Within each suitable layout, we sample vehicle placements, spacing, speeds, and arrival timing, producing different initial positions and distances to the goals along the selected routes.
Vehicle sizes, traffic composition, and supported maneuvers also vary across scenes.
Geometric checks retain only scenes in which the conflicting vehicle is initially occluded, and reject any scene in which the sampled sizes, orientations, and placements make vehicles overlap at the start.
The validation source maps and all generated evaluation scenes are excluded from policy-training rollouts, which use the separate training split.
The policies therefore encounter these layouts only during evaluation.

\subsection{Approaching Phantom Traffic for Training}
\label{sec:phantom_training}

Restricting observations changes the information available to a policy, but does not directly control which hidden conflicts arise during training.
To make such conflicts more frequent, we add moving vehicles to the recorded scenes at training time only. They are placed on nearby lanes, preferably behind occluding entities, and drive toward a randomly chosen reference agent.
These \emph{phantoms} are physical participants in the simulation: they can become visible and collide with other vehicles, unlike hypothetical participants maintained within an online planner~\cite{koschi2020set,zhang2021improved}.
The learning agents share a copy of the same policy, while phantoms follow scripted trajectories.

\paragraph{Occlusion-conditioned placement}

At the start of each episode, we pick one of the controlled agents at random as the reference agent. Phantoms are placed at lane points in front of it. Under partial observability, these points must also lie outside its view, behind the occlusion boundary given by the angular distance map (Section~\ref{sec:angular_visibility}). Under full observability, this visibility condition is dropped. To ensure that it approaches the reference agent, we accept a lane point as a spawn position only if the next point along the lane, i.e., the phantom's next position, is closer to the agent. This check is purely local: it does not predict where the agent will drive and does not guarantee that the phantom and the agent will actually meet. It makes relevant encounters more likely without dictating how the policy should respond.

We place up to five moving phantoms. For each, we draw one of the remaining lane points uniformly at random and sample the vehicle size. If the phantom would overlap another vehicle, we skip it and do not try again, so some episodes contain fewer than five phantoms.

\paragraph{Scripted motion and parked augmentation}

Each accepted moving phantom follows a chain of waypoints starting at its sampled lane point.
At a lane endpoint, we select uniformly among its continuations.
We sample a nominal speed and interpolate positions by arc length at 0.1\,s intervals to construct a 91-sample trajectory, taking the heading from the current lane segment.
The resulting motion does not react to the learned policy.

The training configuration also supports up to three parked phantoms around the same reference agent, with sampled dimensions and headings aligned to the road edge.
These augment the parked vehicles already present in the recorded scenes.
We place moving vehicles before parked vehicles and recompute observations after each pass.
Moving phantoms are therefore not necessarily hidden behind the newly added parked vehicles.

\subsection{Angular Distance Map}
\label{sec:angular_visibility}

\begin{figure}[t]
  \centering
  \includegraphics[width=0.8\columnwidth]{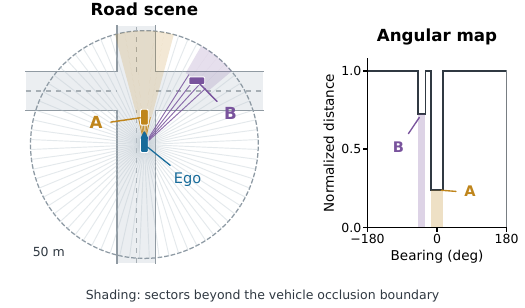}\vspace{-10pt}
  \caption{Angular distance map for two blocking vehicles at an intersection. Left: vehicles A and B contribute their center distances to the bins covered by their angular footprints, shading marks the sectors beyond these boundaries. Right: the corresponding normalized distance profile. Bearings are relative to the ego's heading.}
  \label{fig:angular_distance_map}\vspace{-10pt}
\end{figure}

Alongside phantom-augmented training under partial observability, we evaluate an explicit representation of visibility limits as an auxiliary input to the ego policy: the ego-centered \emph{angular distance map} (Fig.~\ref{fig:angular_distance_map}), which stores the distance to the nearest view-blocking vehicle in each direction.
At each observation step, we divide the full $360^\circ$ field into 72 bins of $5^\circ$, measured relative to the agent's heading, and initialize each bin to the maximum range $R=50\,\mathrm{m}$.
We then project each nearby vehicle's bounding-box corners into angular coordinates and assign its center distance to all bins covered by its angular footprint.

The driving policy receives normalized distances $m_b=\min (1, d_b/R )$, where $d_b$ is the stored distance for each bin.
A value of one indicates that no blocker lies within range, while smaller values indicate nearer occlusion boundaries.
The map thus identifies visibility limits without specifying whether a vehicle is hidden beyond them.

When included in the policy input, the map is processed by a \emph{circular 1D encoder}~\cite{schubert2019circular}.
Each convolution is followed by a ReLU activation and group normalization.
Circular padding connects the first and last angular bins, preserving their adjacency across the $-\pi/\pi$ boundary.

\subsection{Training and Evaluation Protocol}
\label{sec:metrics_statistics}

We train policy agents with PPO in PufferDrive for $2\times10^9$ training steps, using the standard training configuration.
The reward includes only goal reaching, vehicle collisions, and off-road events:
\begin{equation}
    r_t = \mathds{1}[G_t]
          - 0.5\,\mathds{1}[C_t]
          - 0.5\,\mathds{1}[O_t],
    \label{eq:training_reward}
\end{equation}
where $G_t$, $C_t$, and $O_t$ denote the corresponding reward events at step $t$.
Keeping this objective fixed allows us to investigate occlusion handling through the observation and training-scene interventions. Such a sparse reward setup is also used by~\cite{cornelisse2026}.

We compare two kinematic models.
The \emph{classic} model, PufferDrive's default, directly selects steering angle and longitudinal acceleration.
The \emph{adaptive steer-rate} model~\cite{rothenhausler2026comfort} instead keeps acceleration and jerk within human comfort bands by restricting its acceleration and steering-rate actions.
This comparison assesses whether the findings persist under constrained vehicle motion.
For both kinematic models and both training visibility regimes, we compare three variants: a baseline without phantoms, training with phantoms, and training with phantoms and the angular distance map.

We evaluate both full observability and partial observability with vehicle and road-edge occlusions.
The latter adopts the conservative assumption that road edges also block vision.
For the sake of brevity, we omit vehicle-only occlusion results, which follow the same qualitative trends.
We report goal, collision, and off-road rates as mean and standard deviation over three seeds.
In addition to the targeted scenarios, we evaluate ordinary validation scenes and Interactive1k~\cite{distelzweig2026beyond} to check whether the changes preserve broader driving performance.
In the targeted-scenario evaluations, the tested checkpoint controls both the ego and all surrounding vehicles, while parked vehicles remain static.
Changing the checkpoint therefore changes both ego and surrounding traffic behavior.
On Interactive1k, we also evaluate against Intelligent Driver Model (IDM) and log-replayed traffic to assess performance with independently controlled surrounding vehicles.

\section{Results and Discussion}
\label{sec:results}

We structure the results around three questions. Does occlusion affect performance on ordinary driving scenes (Sec.~\ref{sec:res_womd})? How do policies handle encounters with hidden traffic, and does occlusion-aware training with  phantom vehicles change this (Sec.~\ref{sec:res_scenarios})? And do the gains hold against surrounding traffic that does not share the ego's policy (Sec.~\ref{sec:controller_transfer})?

\subsection{WOMD Validation}
\label{sec:res_womd}
We first measure how much occlusion affects performance on ordinary scenes. For policies trained with full observability and no phantoms, restricting visibility at evaluation changes the goal rate by at most 0.1~percentage points on both WOMD validation and Interactive~1k (Table~\ref{tab:womd_val}). The training strategies matter little as well: training under partial observability, adding phantoms, and adding the angular distance map change the goal rate by less than 1~point for both kinematic models, and collision and off-road rates by at most 0.7~points (not in Tab.~\ref{tab:womd_val}). Read in isolation, these results suggest that the policies are robust to occlusion and that occlusion-aware training is unnecessary. Yet the adaptive policy that loses only 0.1~points on validation reaches its goal in only 55.9\% of the parked-car scenarios, as discussed in section below.

\begin{table}[t]
\caption{Goal rate in \% on ordinary scenes with self-play traffic (standard deviation $\le 0.2$ on WOMD validation, $\le 1.0$ on Interactive~1k). Neither restricting visibility at evaluation nor any training strategy changes the result by more than one percentage point.}\vspace{-8pt}
\label{tab:womd_val}
\centering
\footnotesize
\setlength{\tabcolsep}{4pt}
\begin{tabular}{llcccc}
\toprule
\multicolumn{2}{c}{Training setup} & \multicolumn{2}{c}{WOMD validation} & \multicolumn{2}{c}{Interactive 1k} \\
\cmidrule(lr){1-2}\cmidrule(lr){3-4}\cmidrule(lr){5-6}
Observability & Phantoms & Classic & Adaptive & Classic & Adaptive\\
\midrule
\multicolumn{6}{l}{\emph{(a) Evaluation under full observability}} \\
Full    & $\times$           & 98.0 & 95.7 & 97.1 & 92.1 \\
\midrule
\multicolumn{6}{l}{\emph{(b) Evaluation under partial observability}} \\
Full    & $\times$           & 98.0 & 95.6 & 97.2 & 92.1 \\
Partial & $\times$           & 98.0 & 95.7 & 97.0 & 91.9 \\
Full    & $\checkmark$       & 98.0 & 95.7 & 96.9 & 92.2 \\
Partial & $\checkmark$       & 98.1 & 95.9 & 97.3 & 92.0 \\
Partial & $\checkmark$ + ang. map & 98.4 & 96.5 & 96.8 & 92.1 \\
\bottomrule
\end{tabular}\vspace{-10pt}
\end{table}

\begin{table*}[t]
\centering
\begingroup
\footnotesize
\setlength{\tabcolsep}{2.5pt}
\renewcommand{\arraystretch}{1.05}
\newcommand{\sr}[2]{$#1{\scriptstyle\,\pm\,#2}$}
\newcommand{\bsr}[2]{$\mathbf{#1}{\scriptstyle\,\pm\,#2}$}
\newcommand{\yes}{$\checkmark$}
\newcommand{\no}{--}
\newcommand{\na}{}
\caption{Targeted occlusion scenarios. Rates in \% (mean $\pm$ standard deviation). \emph{Train obs.}: observability during training; Partial denotes vehicle and road-edge occlusions. Each scenario is evaluated under partial observability and under full observability. The policy with the angular distance map is evaluated only under partial observability, matching its training.}\vspace{-8pt}
\label{tab:scenario_story}
\resizebox{\textwidth}{!}{%
\begin{tabular}{@{}lcccccccccccccc@{}}
\toprule
\multirow{3}{*}{Train obs.} & \multirow{3}{*}{Phantoms} & \multirow{3}{*}{\begin{tabular}{@{}c@{}}Angular\\ distance\\map\end{tabular}} & \multicolumn{6}{c}{Occluded left turn} & \multicolumn{6}{c}{Parked-car junction} \\
\cmidrule(lr){4-9}\cmidrule(lr){10-15}
 & & & \multicolumn{3}{c}{Partial observability} & \multicolumn{3}{c}{Full observability} & \multicolumn{3}{c}{Partial observability} & \multicolumn{3}{c}{Full observability} \\
\cmidrule(lr){4-6}\cmidrule(lr){7-9}\cmidrule(lr){10-12}\cmidrule(lr){13-15}
 & & & Goal $\uparrow$ & Coll.\ $\downarrow$ & Off-road $\downarrow$ & Goal $\uparrow$ & Coll.\ $\downarrow$ & Off-road $\downarrow$ & Goal $\uparrow$ & Coll.\ $\downarrow$ & Off-road $\downarrow$ & Goal $\uparrow$ & Coll.\ $\downarrow$ & Off-road $\downarrow$ \\
\midrule
\multicolumn{15}{@{}l}{\textbf{Classic}} \\
Full    & \no  & \no  & \sr{91.0}{1.4} & \sr{2.0}{0.3} & \sr{4.3}{0.2} & \sr{91.4}{1.4} & \sr{1.5}{0.4} & \sr{4.0}{0.5} & \sr{89.9}{1.9} & \sr{5.3}{1.6} & \sr{3.2}{0.7} & \sr{89.3}{2.2} & \sr{5.2}{0.9} & \sr{3.5}{1.2} \\
Partial & \no  & \no  & \sr{90.7}{2.8} & \sr{2.1}{1.7} & \sr{4.7}{1.5} & \sr{90.6}{3.0} & \sr{2.5}{1.1} & \sr{4.9}{1.8} & \sr{90.4}{2.6} & \sr{4.9}{0.8} & \sr{3.0}{0.9} & \sr{90.7}{1.4} & \sr{5.0}{0.5} & \sr{3.2}{1.1} \\
Full    & \yes & \no  & \sr{93.1}{2.5} & \sr{0.2}{0.1} & \sr{4.0}{1.7} & \bsr{93.3}{2.4} & \bsr{0.1}{0.1} & \sr{3.9}{1.5} & \sr{92.3}{2.0} & \sr{1.3}{0.5} & \sr{3.7}{0.9} & \sr{93.7}{0.9} & \sr{0.9}{0.4} & \sr{3.0}{0.6} \\
Partial & \yes & \no  & \sr{91.8}{2.8} & \bsr{0.1}{0.1} & \sr{4.7}{1.6} & \sr{93.1}{2.6} & \sr{0.2}{0.2} & \bsr{3.8}{1.7} & \sr{95.0}{0.6} & \bsr{0.6}{0.4} & \sr{2.9}{0.7} & \bsr{96.9}{0.8} & \bsr{0.5}{0.2} & \bsr{1.8}{0.3} \\
Partial & \yes & \yes & \bsr{95.3}{2.3} & \bsr{0.1}{0.1} & \bsr{1.1}{0.4} & \na & \na & \na & \bsr{95.6}{1.9} & \sr{0.9}{0.2} & \bsr{1.5}{1.3} & \na & \na & \na \\
\addlinespace[3pt]
\multicolumn{15}{@{}l}{\textbf{Adaptive steer-rate}} \\
Full    & \no  & \no  & \sr{84.1}{2.1} & \sr{5.8}{2.0} & \sr{4.6}{1.7} & \sr{86.8}{2.0} & \sr{4.2}{1.7} & \sr{4.0}{1.4} & \sr{55.9}{2.5} & \sr{40.3}{2.5} & \sr{2.5}{0.3} & \sr{59.7}{2.0} & \sr{35.9}{1.8} & \sr{2.8}{0.6} \\
Partial & \no  & \no  & \sr{84.4}{4.1} & \sr{6.7}{2.3} & \sr{4.9}{2.3} & \sr{87.1}{2.3} & \sr{5.0}{0.9} & \sr{4.1}{1.3} & \sr{55.6}{5.0} & \sr{40.8}{4.5} & \sr{2.3}{0.6} & \sr{58.7}{6.4} & \sr{37.2}{5.7} & \sr{2.6}{0.7} \\
Full    & \yes & \no  & \sr{86.9}{2.9} & \sr{2.7}{1.0} & \sr{5.7}{2.7} & \sr{88.4}{2.3} & \sr{1.6}{0.8} & \sr{4.3}{1.9} & \sr{65.4}{1.9} & \sr{28.6}{1.5} & \sr{2.5}{0.6} & \sr{74.0}{3.0} & \sr{17.8}{3.7} & \sr{2.5}{0.6} \\
Partial & \yes & \no  & \sr{87.4}{1.6} & \bsr{1.7}{0.4} & \sr{4.4}{1.6} & \bsr{89.5}{0.9} & \bsr{0.7}{0.2} & \bsr{2.8}{1.0} & \bsr{69.1}{0.8} & \sr{25.5}{0.9} & \sr{2.1}{0.5} & \bsr{79.5}{1.7} & \bsr{13.0}{1.9} & \bsr{1.9}{0.5} \\
Partial & \yes & \yes & \bsr{91.9}{1.2} & \sr{1.8}{0.2} & \bsr{1.6}{0.8} & \na & \na & \na & \bsr{69.1}{1.4} & \bsr{23.7}{1.4} & \bsr{0.9}{0.3} & \na & \na & \na \\
\bottomrule
\end{tabular}}
\endgroup
\end{table*}

\subsection{Left-Turn and Parked-Car Scenarios}
\label{sec:res_scenarios}

\begin{figure*}[t]
  \centering
  \includegraphics[width=0.8\textwidth]{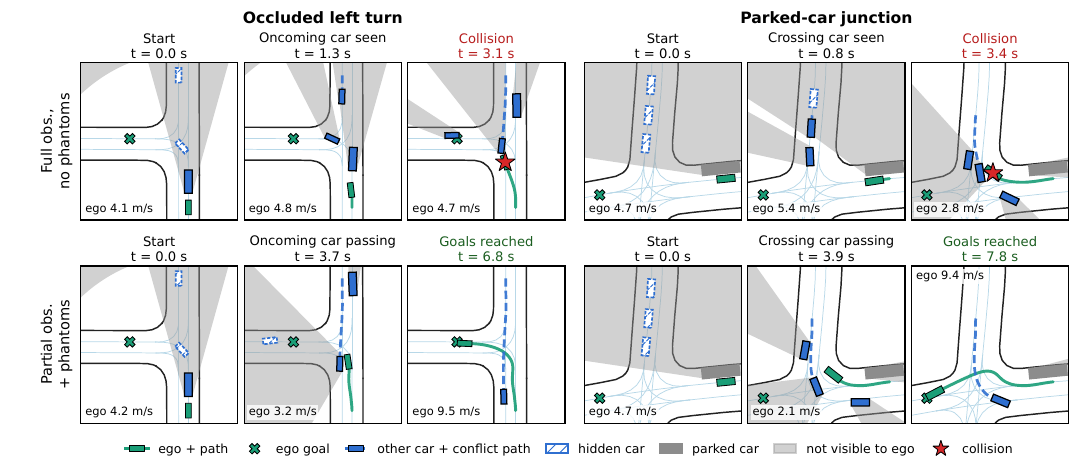}\vspace{-10pt}
  \caption{Occluded left turn (left) and parked-car junction (right) for the adaptive steer-rate model, evaluated with car occlusions. Row labels refer to training. Columns show the start, the first step at which the conflicting vehicle appears in the ego's observation, and the collision (top) or the moment the conflicting vehicle has passed (bottom).}
  \label{fig:occlusion_sequence}\vspace{-10pt}
\end{figure*}
Table~\ref{tab:scenario_story} reports performance on targeted occlusion scenes.

\textbf{Phantoms, not occlusion alone, drive the gains.}
Training under partial observability without phantoms leaves outcomes essentially unchanged: under partial observability goal and collision rates move by less than 1~point for both kinematic models and both scenarios.
Adding phantoms to either training regime lowers collisions and raises goal rates in every case, particularly for the adaptive model on parked cars, where collisions fall from 40.8\% to 25.5\% and goals rise by 13.5~points.
Restricting observations changes what the policy sees but not which conflicts occur. Phantoms add approaching traffic, and thereby encounters in which a vehicle that appears late determines the outcome.

\begin{table*}[t]
\centering
\small
\setlength{\tabcolsep}{3pt}
\renewcommand{\arraystretch}{1.05}
\caption{Interactive 1k under IDM and log-replayed traffic (Mean $\pm$ Standard Deviation; rates are percentages). Full/Partial under Training setup denotes training observability, evaluation uses full observability throughout. At-fault counts only collisions attributed to the evaluated policy.}\vspace{-8pt}
\label{tab:controller_results}
\resizebox{1.6\columnwidth}{!}{%
\begin{tabular}{ccccccccccc}
\toprule
\multirow{2}{*}{Model} & \multicolumn{2}{c}{Training setup} & \multicolumn{4}{c}{IDM} & \multicolumn{4}{c}{Log Replay} \\
\cmidrule(lr){2-3}\cmidrule(lr){4-7}\cmidrule(lr){8-11}
 & Phantoms & Observability & Goal $\uparrow$ & Collision $\downarrow$ & At-fault $\downarrow$ & Offroad $\downarrow$ & Goal $\uparrow$ & Collision $\downarrow$ & At-fault $\downarrow$ & Offroad $\downarrow$ \\

\midrule
Classic & $\times$ & Full & $75.0 \pm 2.2$ & $14.2 \pm 2.2$ & $9.2 \pm 1.5$ & $0.5 \pm 0.1$ & $69.3 \pm 2.0$ & $24.2 \pm 2.2$ & $15.0 \pm 1.6$ & $0.4 \pm 0.0$ \\
Classic & $\times$ & Partial & $76.3 \pm 1.7$ & $11.9 \pm 0.6$ & $7.0 \pm 0.5$ & $0.7 \pm 0.2$ & $68.3 \pm 1.9$ & $25.0 \pm 1.6$ & $15.2 \pm 0.3$ & $0.5 \pm 0.2$ \\
Classic & $\checkmark$ & Full & $\mathbf{78.8} \pm 0.8$ & $9.9 \pm 0.9$ & $7.1 \pm 0.8$ & $0.7 \pm 0.3$ & $71.3 \pm 1.8$ & $23.1 \pm 1.8$ & $14.9 \pm 2.1$ & $0.5 \pm 0.2$ \\
Classic & $\checkmark$ & Partial & $78.3 \pm 1.7$ & $\mathbf{9.4} \pm 1.8$ & $\mathbf{5.8} \pm 1.1$ & $\mathbf{0.4} \pm 0.3$ & $\mathbf{72.4} \pm 0.9$ & $\mathbf{21.6} \pm 0.9$ & $\mathbf{13.3} \pm 0.3$ & $\mathbf{0.3} \pm 0.1$ \\
\midrule
Adaptive & $\times$ & Full & $53.8 \pm 0.7$ & $38.5 \pm 1.3$ & $35.2 \pm 1.6$ & $\mathbf{1.1} \pm 0.2$ & $\mathbf{71.5} \pm 0.3$ & $18.6 \pm 0.3$ & $13.0 \pm 0.6$ & $\mathbf{1.0} \pm 0.1$ \\
Adaptive & $\times$ & Partial & $56.0 \pm 1.0$ & $35.5 \pm 1.3$ & $31.7 \pm 1.5$ & $1.5 \pm 0.2$ & $70.1 \pm 1.1$ & $18.5 \pm 0.5$ & $12.2 \pm 0.3$ & $1.8 \pm 0.6$ \\
Adaptive & $\checkmark$ & Full & $60.6 \pm 0.8$ & $30.4 \pm 0.6$ & $27.2 \pm 0.9$ & $1.3 \pm 0.4$ & $71.1 \pm 1.4$ & $17.5 \pm 2.2$ & $10.4 \pm 1.8$ & $1.5 \pm 0.1$ \\
Adaptive & $\checkmark$ & Partial & $\mathbf{63.3} \pm 0.6$ & $\mathbf{23.7} \pm 1.9$ & $\mathbf{20.5} \pm 1.7$ & $1.6 \pm 0.6$ & $71.3 \pm 1.2$ & $\mathbf{16.5} \pm 1.1$ & $\mathbf{8.8} \pm 0.4$ & $1.7 \pm 0.6$ \\
\bottomrule
\end{tabular}}\vspace{-10pt}
\end{table*}

\textbf{The gains persist under full observability.}
Next we evaluate the same policies with occlusions disabled.
Within each training-observation regime, phantoms improve goal and collision rates in all eight comparisons, and the policy trained with partial observations and phantoms outperforms the standard fully observed policy on both metrics in every scenario.
The largest change is again the adaptive model on parked cars, from 37.2\% to 13.0\% collisions within partially observed training.
Because nothing is hidden at evaluation, these gains cannot stem from better inference about hidden vehicles alone. They indicate that phantoms supply consequential encounters that the logged training scenes rarely contain, and that the resulting behavior carries over to visible conflicts.
The diverse traffic agent results in Section~\ref{sec:controller_transfer} point in the same direction.

\textbf{With phantoms, training under occlusion adds a further gain, mostly for the adaptive model.}
Without phantoms, the training-observation regime makes little difference in these scenarios. With phantoms, training under partial observability lowers collisions in seven of eight comparisons and raises goal rates in six. The benefit is largest for the adaptive steer-rate model on parked cars, where it lowers collisions by a further 3.1~points under partial and 4.8~points under full observability evaluation. The exceptions are on the classic left turn, where differences lie within one standard deviation.
We attribute this to the interaction between phantom placement and kinematics.
Under partial observability, phantoms are placed behind the occlusion boundary and enter the observation late. Under full observability, they are visible from the start.
The classic model can still avoid a late-revealed conflict by braking or steering hard. The adaptive model limits how quickly acceleration and steering can change, so a vehicle that appears at short range may no longer be avoidable. This matches real vehicles, whose actuator limits also bound how fast they can react.
Occlusion-aware phantom training therefore pushes the adaptive policy to act more cautiously, keeping a speed and position from which yielding remains feasible once a vehicle appears.
Fig.~\ref{fig:occlusion_sequence} illustrates this: both policies drive at similar speed until the hidden vehicle is revealed. The phantom-trained policy then decelerates and yields, whereas the baseline accelerates into the conflict.
The adaptive model nevertheless remains the harder case, with 25.5\% of parked-car episodes still ending in collision compared with 0.6\% for the classic model.

\textbf{The angular distance map improves road-edge handling.}
Adding the angular distance map (\ref{sec:angular_visibility}) to partially observed phantom training reduces off-road rates two- to fourfold in all four scenario--kinematic combinations, and raises left-turn goal rates by about 4~points, while parked-car goal rates stay within their standard deviation and collision rates change by at most 1.8~points.
The two interventions are thus complementary: phantoms reduce collisions, the map reduces off-road events, and neither clearly affects the other's metric.

\subsection{Transfer across Traffic Agent Models}
\label{sec:controller_transfer}

Phantom training improves behavior in the targeted scenarios even when nothing is hidden at evaluation. Here, however, all surrounding vehicles share the ego's policy. We therefore test whether the gains hold against traffic modeled differently, replacing the surrounding vehicles with IDM vehicles or log-replayed trajectories. We use Interactive1k~\cite{distelzweig2026beyond} that provides the required log replay recordings. Table~\ref{tab:controller_results} reports the same policies as before, evaluated with full observability -- similar results are observed under partial observability evaluation.

\textbf{Occlusion-aware phantom training yields the fewest at-fault collisions in every setting.}
Phantom augmentation lowers the collision rate against both agent models for both kinematic models and both training regimes, and raises the goal rate against IDM in all four cases; against replay, goal rates change by less than 2~points for the adaptive model and rise by 2.0 and 4.1~points for the classic model.
At-fault collisions, which count only collisions attributed to the evaluated policy, separate the policy's own errors from collisions caused by surrounding traffic.
They fall in all eight comparisons, and the policy trained with phantoms under partial observability has the lowest collision and at-fault rates across both observation modes and agent model comparisons.
Relative to standard training, this policy removes 11--42\% of at-fault collisions, most for the adaptive model against IDM (35.2\% to 20.5\%).
Off-road rates remain below 2\% throughout.
As in Table~\ref{tab:scenario_story}, phantoms help most for the adaptive model, and most when combined with occlusion-aware training.

\section{Conclusion}
\label{sec:conclusion}

We asked whether restricting visibility during self-play teaches driving policies to handle hidden traffic. On ordinary \ac{WOMD} scenes, occlusion barely affects performance, which suggests that the policies are robust to it. Targeted left-turn and parked-car scenarios show otherwise: the same policies collide frequently when a hidden vehicle determines the right decision. Training with occluded observations does not reduce these failures, because it changes what a policy sees but not how often hidden traffic actually matters.

Phantom vehicles address this directly. Scripted traffic approaching from occluded regions reduces collisions in every scenario for both kinematic models, and the gains persist when nothing is hidden at evaluation. They also carry over to IDM and log-replayed traffic, where phantoms with occluded training yield the fewest at-fault collisions. The benefit is largest for the adaptive steer-rate model, whose bounded acceleration and steering rates prevent it from resolving late-revealed conflicts reactively and force it to anticipate them. The angular distance map complements phantoms by reducing off-road events. 

The main limitation of our augmentation is also its most promising extension.
The placement rule samples phantoms at random from the eligible occluded lane points and is blind to which hidden conflicts the policy still fails.
An adaptive placement strategy that selects, at each reset, the occluded positions and arrival timings on which the current policy is weakest would turn the augmentation into a curriculum over hidden conflicts and make every training step count toward the encounters that matter.
More broadly, self-play on recorded scenes can leave policies untested on critical hidden conflicts. Shaping the encounter distribution, rather than only observations, helps reinforcement-learning driving policies handle situations where hidden traffic determines the outcome.

\section{Acknowledgement}
This research was funded by the Deutsche Forschungsgemeinschaft (DFG, German Research Foundation) under grant number 539134284, through EFRE (FEIH\_2698644) and the state of Baden-Württemberg.
\begin{center}
\raisebox{-0.5\height}{\includegraphics[width=0.42\columnwidth]{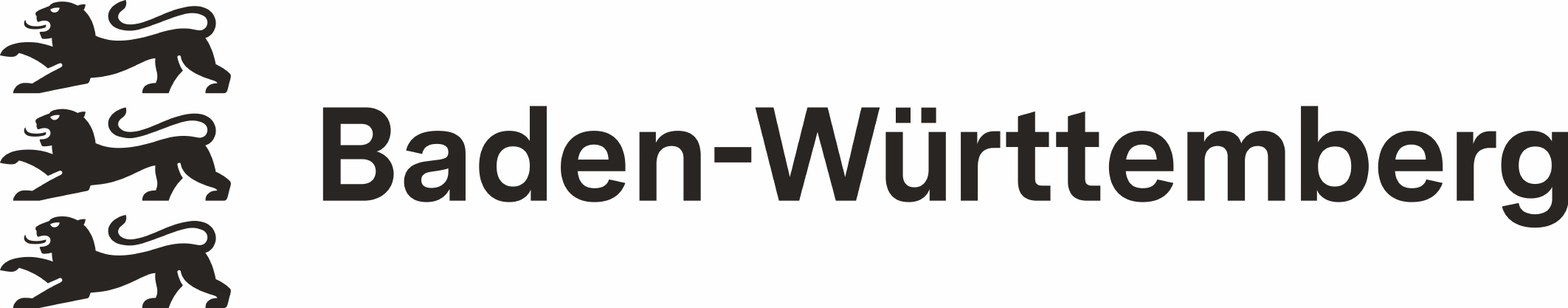}}
\hspace{0.04\columnwidth}
\raisebox{-0.5\height}{\includegraphics[width=0.42\columnwidth]{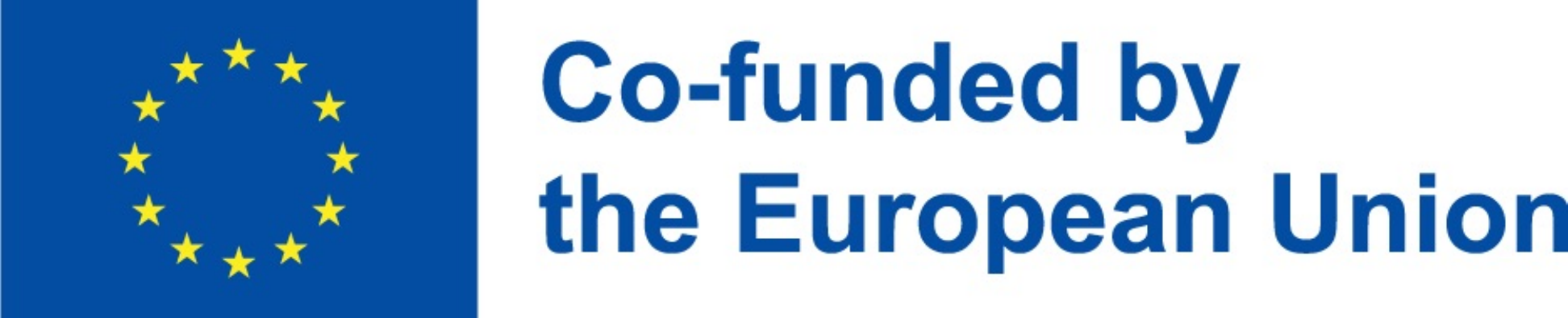}}
\end{center}

\bibliographystyle{IEEEtran}
\bibliography{root}
\onecolumn
\appendices
\end{document}